\documentclass[10pt,letterpaper]{article}
\usepackage{arxiv}
\usepackage[T1]{fontenc}
\usepackage[utf8]{inputenc}
\usepackage{graphicx}
\usepackage{amsmath,amssymb}
\usepackage{booktabs,array}
\usepackage[numbers,sort&compress]{natbib}
\usepackage[hyphens]{url}
\usepackage{xcolor}
\usepackage{microtype}
\usepackage[font=small,labelfont=bf]{caption}
\usepackage{placeins}
\definecolor{linkblue}{rgb}{0.12,0.30,0.48}
\usepackage[breaklinks,colorlinks,allcolors=linkblue]{hyperref}
\hypersetup{pdftitle={HOI-GPT: Agentic 4D Hand-Object Reconstruction},pdfauthor={Dinglong Fang, Jingcheng Zheng, Hao Zhu, Jiemin Fang, Xiao-Xiao Long},pdfsubject={Research preprint}}
\renewcommand{\shorttitle}{HOI-GPT: Agentic 4D Hand-Object Reconstruction}
\renewcommand{\headeright}{Preprint}
\renewcommand{\undertitle}{Preprint}
\title{HOI-GPT: Agentic 4D Hand-Object Reconstruction}
\author{%
Dinglong Fang$^{1,3}$ \quad Jingcheng Zheng$^{1}$ \quad Hao Zhu$^{1}$ \quad Jiemin Fang$^{2}$ \quad Xiao-Xiao Long$^{1}$ \\[6pt]
\normalfont $^{1}$Nanjing University \quad $^{2}$Huawei \quad $^{3}$LogicOrigin
}

\date{\textbf{Project page}\quad\urlstyle{same}\url{https://hoi-gpt.github.io/}}
\begin{document}
\maketitle
\begin{abstract}
Reconstructing 4D hand--object interactions from monocular video remains challenging due to severe occlusions, motion blur, rapidly changing contact states, and imperfect object geometry. Existing methods often rely on predefined optimization objectives and stable-contact assumptions, making them vulnerable to ambiguous visual observations and highly dynamic interactions. We introduce HOI-GPT, the first agentic framework that places a multimodal agent directly in the loop of 4D hand--object interaction reconstruction. Unlike conventional pipelines that follow fixed optimization procedures, HOI-GPT reformulates reconstruction as an adaptive, feedback-driven process of reasoning, geometric correction, and verification. HOI-GPT integrates visual-geometric reasoning, feedback-driven reconstruction refinement, and phase-adaptive temporal tracking, enabling robust reconstruction even under dynamic contacts and imperfect object geometry. Experiments on DexYCB, HO3D-v3, and challenging in-the-wild videos demonstrate improved contact consistency and robustness to imperfect object geometry and highly dynamic manipulations.
\end{abstract}
\begin{center}
\centering
\includegraphics[width=\linewidth]{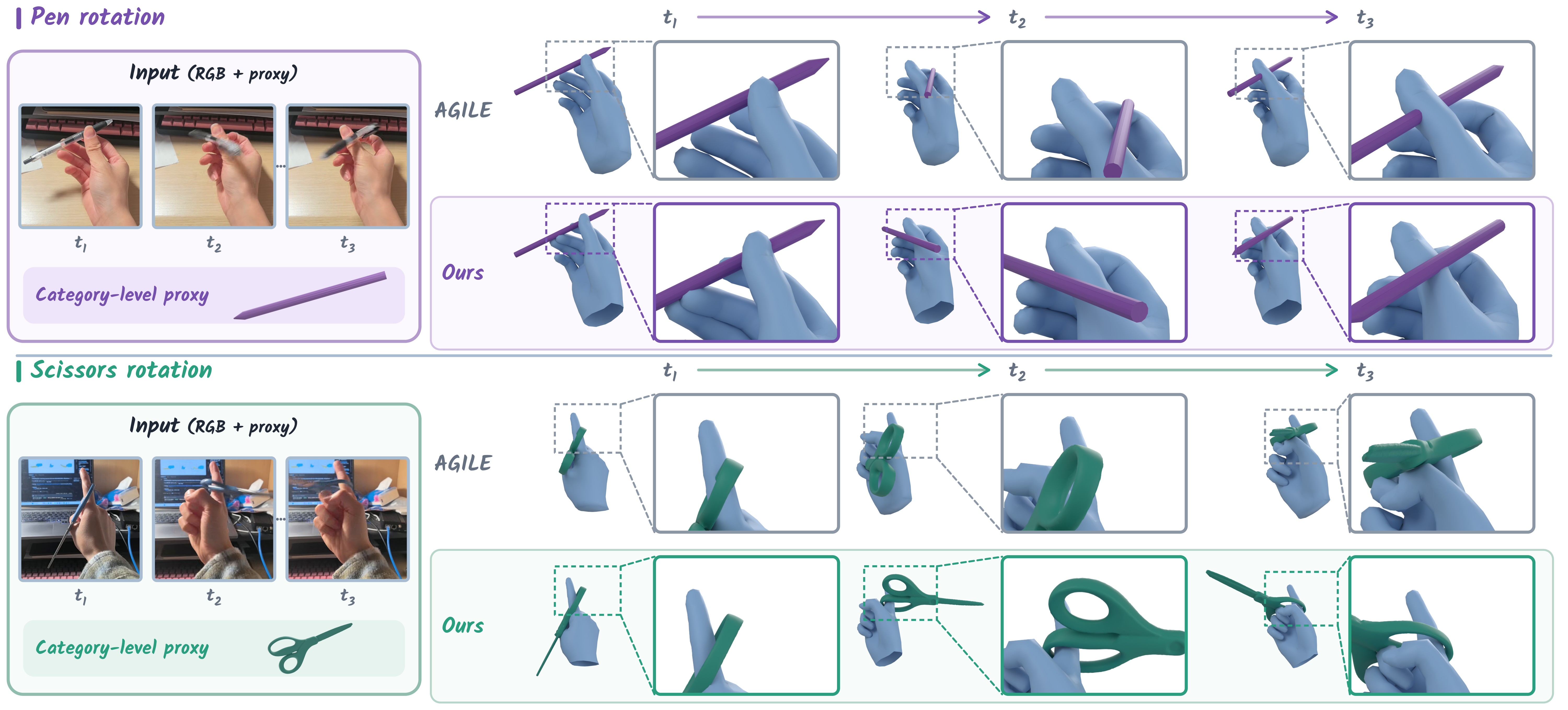}

\captionsetup{hypcap=false}
\captionof{figure}{Dynamic hand--object interaction reconstruction with
category-level proxy meshes. Input RGB frames and the corresponding proxy
are shown on the left; reconstructions by AGILE and HOIGPT are compared
at three selected timestamps on the right. The top example shows pen
rotation, and the bottom example shows scissors rotation. Each timestamp
includes a hand--object rendering and a close-up of the interaction region.}
\captionsetup{hypcap=true}
\label{fig:teaser}
\end{center}

\section{Introduction}
\label{sec:intro}

Reconstructing dynamic 4D hand--object interactions (HOI) from monocular videos~\cite{liu2021hoi,ye2023diffhoi,ye2024ghop} is important for scalable manipulation data collection and embodied intelligence, yet remains challenging in unconstrained scenarios. Two difficulties are particularly critical: \textbf{visual ambiguity}, as occlusions and motion blur make it difficult to recover high-quality hand and object geometry~\cite{chen2022alignsdf,ye2022whats,liu2025easyhoi}; and \textbf{highly dynamic interactions}, where fast motion and changing contacts make optimization brittle and highly dependent on initialization. Addressing these challenges requires reasoning about interaction errors and adapting the reconstruction process accordingly.

Recent work has advanced monocular HOI reconstruction through joint geometry estimation and generative priors (HOLD~\cite{fan2024hold}, MagicHOI~\cite{wang2025magichoi}), dynamic object reconstruction (DynHoR~\cite{Jiang_2025_CVPR}), and evolving contact constraints (OpenCHOIR~\cite{xu2026openchoir}). AGILE~\cite{shi2026agile} employs an agentic pipeline for object asset generation, while ArtHOI~\cite{wang2026arthoi} uses multimodal models to infer contact cues. However, the subsequent geometric reconstruction in these approaches remains largely governed by \textbf{predefined optimization procedures}. Their use of agents or foundation models does not directly enable an agent to diagnose, execute, and verify corrective actions on reconstructed hand--object configurations.

We introduce \textbf{HOI-GPT}, the first \textbf{agent-directed, closed-loop framework for 4D HOI reconstruction}. Rather than treating multimodal reasoning as a source of auxiliary priors, HOI-GPT places a multimodal agent directly in the reconstruction loop to \textbf{diagnose geometric inconsistencies, select targeted corrections, and verify their outcomes}.

To address \textbf{visual ambiguity caused by occlusions and motion blur}, HOI-GPT performs feedback-driven geometric correction at selected anchor frames. The agent reasons over RGB observations, rendered hypotheses, and geometric diagnostics, then invokes deterministic tools to adjust object pose, contact associations, and hand articulation. Execution feedback guides further revisions when needed. This interaction-centric strategy enables contact-consistent reconstruction even with retrieved or coarsely generated category-level object proxies, using a supplied metric-scale prior instead of instance-accurate meshes.

To handle \textbf{highly dynamic interactions}, HOI-GPT propagates accepted anchor corrections through \textbf{phase-adaptive temporal reconstruction}. During stable grasps, contact-skin rigid alignment preserves hand--object configurations despite proxy mismatch; during transitions, RGB-conditioned pose optimization and updated contact associations accommodate changing relative motion. This design exploits stable contact when available without imposing it on highly dynamic interactions.

Experiments on DexYCB and HO3D-v3 videos show that HOI-GPT achieves \textbf{superior contact consistency even with approximate object geometry}. Qualitative results further demonstrate coherent reconstructions in in-the-wild videos and fast, contact-changing manipulations such as pen spinning.

Our contributions are summarized as follows:
\begin{itemize}
    \item We introduce \textbf{HOI-GPT}, the first agent-directed framework that brings closed-loop multimodal reasoning into 4D HOI reconstruction with approximate object proxies.

    \item We develop \textbf{feedback-driven geometric correction}, linking agentic diagnosis and targeted tool execution with outcome verification and iterative revision.

    \item We propose \textbf{phase-adaptive temporal reconstruction} that combines contact-preserving alignment during stable grasps with visual and contact-guided tracking during dynamic transitions.
\end{itemize}
\section{Related Works}
\label{sec:related_works}

\paragraph{3D Hand Reconstruction.}
MANO~\cite{romero2017mano} provides a parametric representation for articulated hand reconstruction. HaMeR~\cite{pavlakos2024hamer} and WiLoR~\cite{potamias2025wilor} improve in-the-wild hand estimation, while HaWoR~\cite{zhang2025hawor} extends reconstruction to world-space hand motion. However, hand-only estimates~\cite{boukhayma2019hand,zhang2019handmesh,zhou2020handcapture,yang2020seqhand,yu2025dynhamr} lack explicit object-contact constraints and remain unreliable under occlusion~\cite{fu2023deformer}. HOI-GPT uses these estimates as initialization and corrects interaction-related errors through agent-guided refinement.

\paragraph{3D Object Reconstruction and Generation.}
NeRF~\cite{mildenhall2020nerf} and 3D Gaussian Splatting~\cite{kerbl2023gaussians} reconstruct objects from observed views, leaving occluded surfaces underconstrained. Generative methods~\cite{liu2023zero123,long2024wonder3d,hong2023lrm,tang2024lgm,xu2024instantmesh} such as TRELLIS~\cite{xiang2025trellis} and Hunyuan3D~2.0~\cite{hunyuan2025hunyuan3d} produce complete assets but may differ from the observed instances. AGILE~\cite{shi2026agile} employs agent-supervised generation and texture refinement to improve object tracking. In contrast, HOI-GPT operates on approximate object proxies and prioritizes interaction refinement over asset fidelity.

\paragraph{Monocular Hand--Object Reconstruction.}
HOLD~\cite{fan2024hold} jointly reconstructs hands and objects but relies on SfM initialization~\cite{schoenberger2016sfm}. BIGS~\cite{on2025bigs} extends reconstruction to bimanual interactions using 3D Gaussians, while MagicHOI~\cite{wang2025magichoi} employs diffusion priors for occluded geometry. AGILE~\cite{shi2026agile} introduces anchor-based tracking with agent-guided object generation. Contact-aware methods~\cite{hasson2019obman,yang2021cpf,grady2021contactopt} further improve interaction consistency: ROHIT~\cite{zhu2026rohit} exploits stable-grasp constraints, OpenCHOIR~\cite{xu2026openchoir} dynamically updates explicit contact correspondences, and ArtHOI~\cite{wang2026arthoi} uses multimodal reasoning to infer contact states for optimization. Nevertheless, recovering from erroneous initialization and refining evolving contacts remain challenging. HOI-GPT addresses these limitations through agent-guided, mesh-grounded contact reasoning, explicit geometric editing, and phase-adaptive temporal reconstruction.
\section{Method}
\label{sec:method}

\begin{figure}[t]
    \centering
    \includegraphics[width=\textwidth]{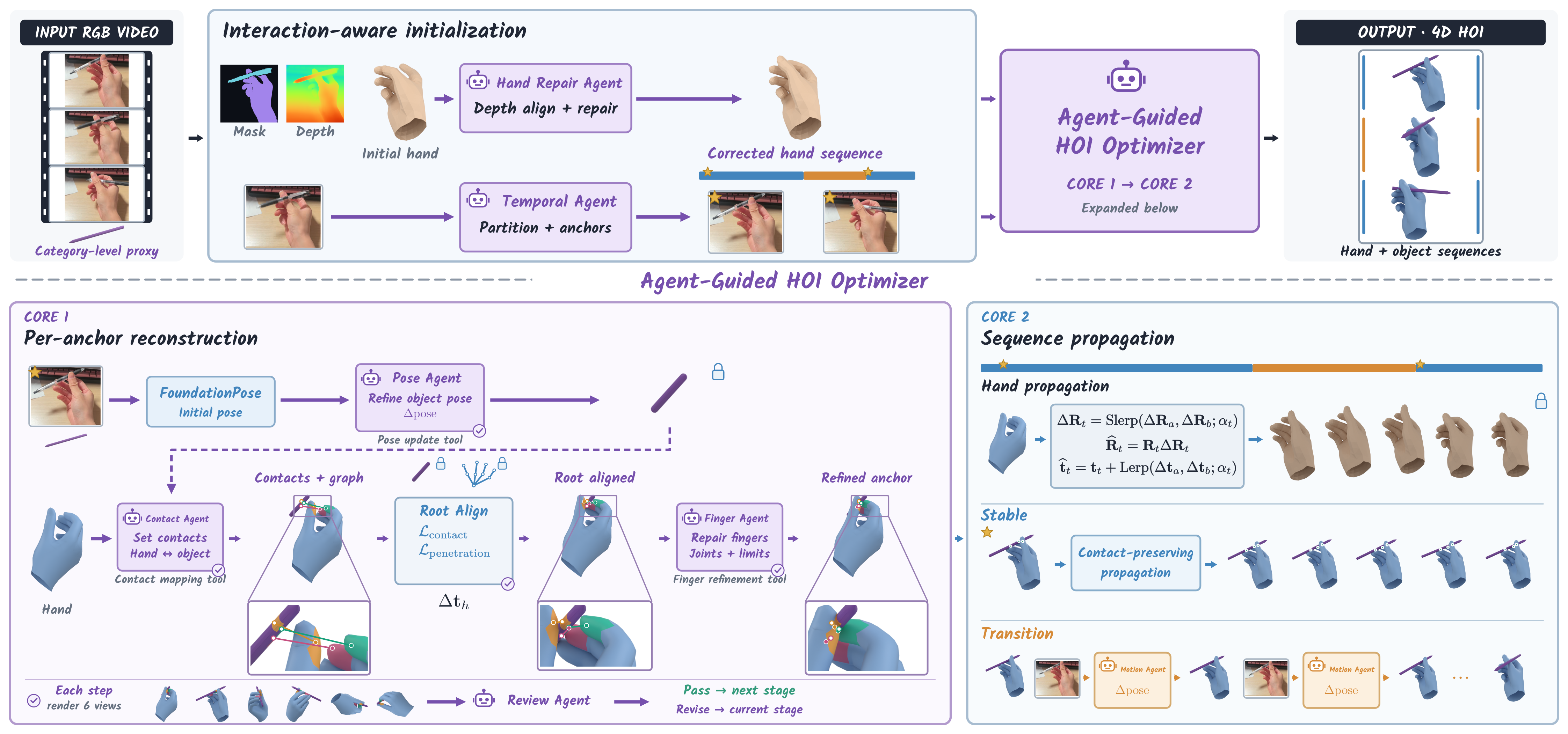}
    \caption{Overview of HOI-GPT. A multimodal agent analyzes the initialized hand--object sequence, selects anchor-level geometric edits, and reviews their outcomes through execution feedback. Accepted anchors guide hand-correction propagation and phase-adaptive object reconstruction, using contact-skin rigid transport during stable grasps and observation-driven pose updates during transitions.}
    \label{fig:method_overview}
\end{figure}

Given monocular RGB frames, camera intrinsics, and a category-level object proxy $\mathcal M^o$, HOI-GPT reconstructs camera-relative hand--object motion. A multimodal agent diagnoses errors, selects constrained geometric edits, and reviews their execution. Accepted anchors guide phase-adaptive reconstruction of the full sequence.

\subsection{Agentic Reconstruction Controller}

The controller maintains the current hand configurations, object poses, surface-contact associations, interaction phases and anchors, and inspection renders with geometric diagnostics.

\paragraph{Multimodal evidence and reasoning roles.}
A GPT-6-family multimodal model performs six roles: hand repair, interaction planning, pose correction, contact association, finger refinement, and verification; \texttt{gpt-6-astra} supplies RGB-based contact-semantic annotation. Shared instructions specify the objective, stage dependencies, and permitted tools; role-specific instructions define the evidence and decisions. Each role receives relevant RGB frames, inspection renders, editable and locked variables, geometric diagnostics, and preceding execution feedback. Labeled crops and contact sheets use task-dependent resolutions. RGB evidence grounds contact decisions, while front, side, back, and object-only renders expose hypothesized surface relationships and occlusions. Ambiguous contacts retain uncertain labels until evidence supports separation. Temporal planning additionally considers neighboring frames and contact evolution.

\paragraph{Structured actions and constrained execution.}
Each action specifies an operation, target frames or regions, parameters, and editable scope. Available operations cover hand repair, phase and anchor planning, rigid object-pose correction, contact association, root translation, and local articulation refinement. Deterministic, stage-specific tools validate required fields, parameter bounds, surface references, and accepted dependencies before execution. Root correction fixes articulation and object pose; finger refinement fixes the corrected root and object pose; object-motion tools operate on the frozen hand sequence. Contact semantics, surface mappings, and solver targets are stored separately. Geometric edits rebuild the mappings on the current mesh, updating both hand-skin subsets and finite object patches as contact migrates.

\paragraph{Proposal, execution, and review.}
The agent proposes a permitted action from the current evidence and preceding feedback. The tool returns a candidate state and a report of execution status, consumed dependencies, scope checks, and geometric measurements. The verification role compares the candidate with the accepted state and RGB observations. Review checks rigid transforms, surface references, locked variables, and dependencies, then compares object placement, orientation, occlusion, articulation, contact, and temporal consistency against RGB evidence. Geometric validity and visual plausibility are assessed separately through measured contact gaps and intersections and multimodal interaction review.

Review returns \emph{accept}, \emph{revise}, or \emph{fail}. Acceptance updates the reconstruction state and makes it available to dependent stages. Revision retains the last accepted state and returns the attempted operation, localized inconsistencies, and residuals to guide the next proposal. Failure records an invalid or unexecutable attempt, or the inability to proceed within the current constraints, while retaining the accepted state. Only accepted states supply subsequent stages.

\paragraph{Iteration budget.}
Tasks follow stage dependencies, with at most eight candidate attempts per registered stage. Each numerical solver invocation allows up to 300 function evaluations, or a smaller request-specific budget. Role instructions, JSON action interfaces, and tool-specific settings are provided in the supplementary material.

\subsection{Interaction-Aware Initialization and Anchor Planning}
\label{sec:initialization}

We retrieve or coarsely generate an object proxy and scale it using available object-size information. WiLoR~\cite{potamias2025wilor} initializes MANO hands~\cite{romero2017mano}, and MoGe~\cite{wang2025moge} estimates monocular depth. We estimate a shared hand shape from valid frames, calibrate depth to rendered hand depth using robust ratios, and use the residuals to refine hand-root translation along the viewing ray.

\noindent\textbf{Hand initialization repair.}
The hand-repair role compares RGB, rendered hands, and neighboring poses to locate articulation errors and temporal outliers. It specifies bounded corrections to affected joints or repairs an outlier using valid neighboring poses. The tool preserves the initialized hand root and shape.

\noindent\textbf{Interaction-phase inference and anchor selection.}
The temporal-planning role records interval boundaries, stable-grasp or transition labels, and anchors. Stable grasps exhibit persistent surface associations and approximately rigid motion of contacting hand skin relative to the object; the interval's first frame serves as its reconstruction anchor. Visual cues initialize the phase plan, which is revised using contact evidence and geometric residuals. Migration of the associated object patches can change the phase assignment even when the same finger remains engaged.

\subsection{Anchor-Level Geometric Editing}
\label{sec:anchor}

At each anchor, the agent corrects object pose, establishes contact associations, and refines the hand hierarchically.

\noindent\textbf{Object pose correction.}
FoundationPose~\cite{wen2024foundationpose} or proxy-feature/RGB initialization supplies the anchor pose. Comparing RGB with the rendered proxy, the pose role proposes rotation and translation increments. The tool applies $\mathbf R'=\exp([\delta\boldsymbol\omega]_\times)\mathbf R$ and $\mathbf t'=\mathbf t+\delta\mathbf u$ to the fixed proxy and renders the result for review before contact association.

\noindent\textbf{Surface-grounded contact association.}
The contact role matches hand regions to object-surface patches using RGB and complementary inspection views. Each edge in the bipartite contact graph stores MANO skin vertices $S_e$, a finite object-local triangle patch, a confirmed/uncertain/released label, and camera-depth ordering. Calibrated ray--mesh queries resolve selected object regions to triangle IDs and barycentric coordinates; anatomical skinning regions identify hand vertices. Confirmed and uncertain edges form the active set $\mathcal E_a^{\mathrm{act}}$ at anchor $a$; released edges remain recorded outside optimization. Pose and hand edits rebuild surface mappings, updating skin subsets and object patches when contacts migrate.

\noindent\textbf{Hierarchical hand refinement.}
The agent first assesses whether a global translation can resolve the error. Root refinement fixes articulation and object pose:
\begin{equation}
    \delta\mathbf t_a^* =
    \arg\min_{\delta\mathbf t_a\in\mathcal B_a}
    \mathcal L_c(\delta\mathbf t_a;\mathcal E_a^{\mathrm{act}})
    +\lambda_p\mathcal L_p
    (\delta\mathbf t_a;\mathcal M^o,\mathbf T_a^o),
    \label{eq:root_refinement}
\end{equation}
where $\mathcal B_a$ bounds the translation update, $\mathcal L_c$ measures selected skin vertices against assigned patches with a prescribed offset, and $\mathcal L_p$ penalizes sampled hand penetration using the object SDF at pose $\mathbf T_a^o$. For remaining articulation errors, the agent selects bone rotations, joint displacements, or root-pinned fingertip adjustments. Bounded least-squares fitting converts these targets to MANO local rotations while fixing unselected joints and the corrected root.

\noindent\textbf{Failure diagnosis and targeted revision.}
Review localizes errors to object pose, contact association, articulation, or phase assignment and triggers the corresponding pose update, reassociation, finger edit, or phase revision. An anchor is accepted after valid execution, contact review, and satisfactory interaction assessment. Revising an accepted anchor or phase plan recomputes dependent hand corrections and object trajectories.

\subsection{Phase-Adaptive Temporal Reconstruction}
\label{sec:propagation}

Accepted anchor corrections guide hand reconstruction and phase-dependent object tracking throughout the sequence.

\noindent\textbf{Anchor-based hand correction transfer.}
At each accepted anchor, we compute the translation difference and relative local-joint rotations between the initialized and corrected MANO hands. Linear interpolation and SLERP interpolate these corrections over source timestamps. At frame $t$, the translation correction is added to the initialized root, and each local rotation is right-multiplied by its interpolated correction. This preserves temporal variations in the initialized motion while transferring anchor corrections.

\noindent\textbf{Stable grasps: contact-skin rigid transport.}
Applying the inverse anchor pose to selected corrected skin vertices gives object-local reference points $\mathbf q_{e,v}$. At frame $t$, we align them to the corresponding corrected hand vertices $\hat{\mathbf h}_{t,v}$:
\begin{equation}
    \mathbf T_t^{o*} =
    \arg\min_{\mathbf T\in SE(3)}
    \sum_{e\in\mathcal E_k^{\mathrm{act}}}
    \frac{1}{|\mathcal E_k^{\mathrm{act}}||S_e|}
    \sum_{v\in S_e}
    \left\|\mathbf T\mathbf q_{e,v}
    -\hat{\mathbf h}_{t,v}\right\|_2^2,
    \label{eq:stable_propagation}
\end{equation}
where $k$ is the accepted anchor. Weighted Kabsch alignment gives equal total influence to each contact region and preserves the anchor-established configuration, including residual offsets from the proxy surface. Alignment residuals and contact gaps assess the stable-grasp hypothesis.

\noindent\textbf{Dynamic transitions: observation-driven pose updating.}
The agent updates feature observations and contact associations as interactions change. Named proxy features, such as endpoints or ring landmarks, retain feature indices and object-local 3D positions. Visible features are associated with image locations and uncertainties; reprojection uses these visible observations. Starting from the preceding pose, the solver estimates a bounded increment:
\begin{equation}
    \boldsymbol\xi_t^* =
    \arg\min_{\boldsymbol\xi\in\mathcal B_t}
    \mathcal E_{\mathrm{RGB}}
    +\mathcal E_{\mathrm{contact}}
    +\mathcal E_{\mathrm{order}}
    +\|W_{\mathrm{inc}}\boldsymbol\xi\|_2^2,
    \label{eq:transition_optimization}
\end{equation}
where $\mathcal B_t$ bounds the pose increment and the four terms measure feature reprojection, active contact-patch distance, hand--object depth ordering, and weighted increment regularity. Contact-free portions omit the contact and ordering terms. Each pose initializes the next frame. The agent reviews poses and diagnostics over each transition block, revising inconsistent feature or contact associations before accepting the block for further propagation.

\section{Experiments}

\subsection{Experimental Setup}
\label{sec:exp_setup}

\begin{figure}[!t]
\centering
\includegraphics[width=\textwidth]{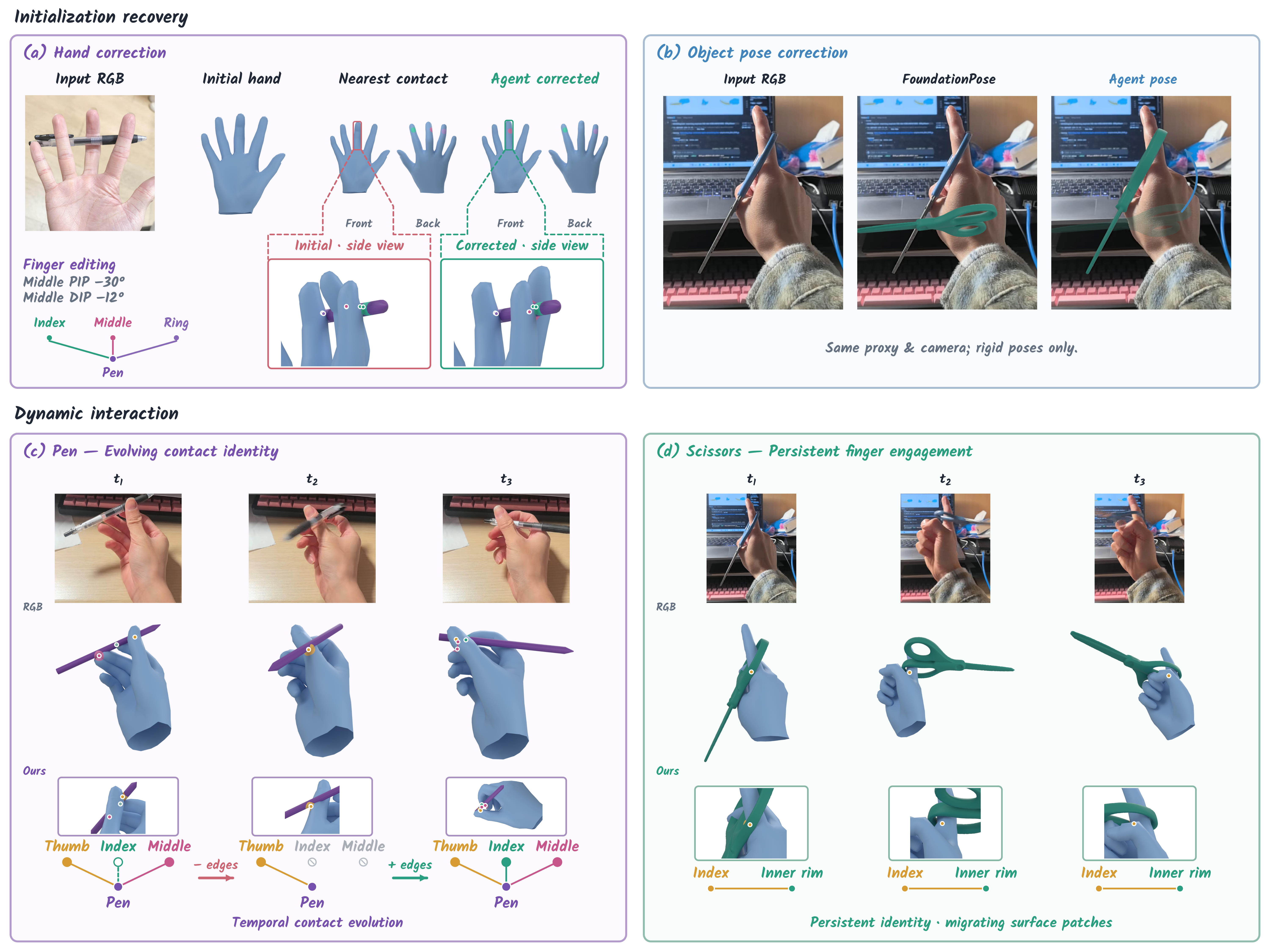}
\caption{\textbf{In-the-wild challenging interactions.}
(a) Contact reasoning and finger editing correct inaccurate
hand initialization and contact associations.
(b) Pose refinement corrects the erroneous FoundationPose
initialization using the same object proxy.
(c) Pen spinning illustrates frequent contact transfers
between fingers.
(d) Scissors rotation demonstrates reconstruction under
rapid object motion and evolving contact regions.}
\label{fig:challenging_interactions}
\end{figure}

\noindent\textbf{Datasets.}
We evaluate our method on HO3D-v3~\cite{hampali2020honnotate,hampali2021ho3dv3} and DexYCB~\cite{chao2021dexycb}, which provide ground-truth hand and object poses for quantitative evaluation. We additionally demonstrate HOI-GPT on in-the-wild videos featuring diverse objects, severe occlusions, and challenging dynamic interactions, with qualitative results presented in Fig.~\ref{fig:challenging_interactions}. All experiments use monocular RGB videos as observations, without access to ground-truth hand or object poses during reconstruction.

\noindent\textbf{Baselines and Evaluation Protocols.}
We compare HOI-GPT with OpenCHOIR~\cite{xu2026openchoir} and AGILE~\cite{shi2026agile} under three geometry settings: \emph{GT} uses ground-truth object meshes, \emph{Generated} uses each method's generated proxy, and \emph{Retrieved} uses a category-level proxy retrieved for HOI-GPT. We denote these HOI-GPT variants as HOI-GPT-GT, HOI-GPT-Generated, and HOI-GPT-Retrieved. HOI-GPT, AGILE, and OpenCHOIR are evaluated using the same evaluation configuration on an 18-sequence subset of DexYCB and an 18-sequence subset of HO3D-v3.

\noindent\textbf{Evaluation Metrics.}
We report five metrics covering hand accuracy, hand--object alignment, contact consistency, object pose, and physical plausibility. Hand accuracy is measured by root-relative Mean Per-Joint Position Error (MPJPE, mm). Hand-relative Chamfer Distance ($\mathrm{CD}_h$, cm$^2$) measures object surface discrepancy in the hand-root coordinate frame. Object pose accuracy is evaluated using ADD-S (mm), the mean nearest-neighbor distance between model points transformed by predicted and ground-truth poses. Penetration Rate (PR, \%) measures the percentage of hand-surface vertices penetrating the object beyond a predefined tolerance. Tolerance-aware Contact F1 (TC-F1, \%) evaluates agreement between predicted and ground-truth contact regions, using a 5\,mm surface-distance threshold and a 5\,mm geodesic matching tolerance on canonical MANO.

\begin{table}[tp]
    \centering
    \caption{Quantitative comparison on DexYCB and HO3D-v3. Geometry: GT meshes, method-generated proxies (Generated), or category-level retrieval for HOI-GPT (Retrieved). Lower is better except TC-F1.}
    \label{tab:comparison}
    \footnotesize
    \setlength{\tabcolsep}{3pt}

    \begin{tabular*}{\textwidth}{@{\extracolsep{\fill}}ll*{10}{c}@{}}
        \toprule
        & &
        \multicolumn{5}{c}{DexYCB} &
        \multicolumn{5}{c}{HO3D-v3} \\
        \cmidrule(lr){3-7}
        \cmidrule(lr){8-12}

        Method & Geometry
        & MPJPE $\downarrow$
        & $\mathrm{CD}_{h} \downarrow$
        & TC-F1 $\uparrow$
        & ADD-S $\downarrow$
        & PR $\downarrow$
        & MPJPE $\downarrow$
        & $\mathrm{CD}_{h} \downarrow$
        & TC-F1 $\uparrow$
        & ADD-S $\downarrow$
        & PR $\downarrow$ \\

        & &
        (mm) & (cm$^{2}$) & (\%) & (mm) & (\%)
        & (mm) & (cm$^{2}$) & (\%) & (mm) & (\%) \\
        \midrule

        OpenCHOIR~\cite{xu2026openchoir} & GT
        & 13.02 & 30.62 & 30.10 & 139.59 & 5.43
        & \textbf{4.43} & 10.94 & 50.67 & 31.69 & 4.58 \\

        & Generated
        & 13.15 & 195.47 & 27.66 & 261.88 & \textbf{3.80}
        & 11.61 & 119.23 & 21.00 & 273.18 & \textbf{2.10} \\

        \midrule

        AGILE~\cite{shi2026agile} & GT
        & 12.01 & 90.72 & 47.32 & 116.38 & 5.07
        & 4.52 & 22.07 & 53.37 & 20.95 & 6.81 \\

        & Generated
        & 12.20 & 198.19 & 41.40 & 178.02 & 5.94
        & 4.95 & 35.77 & 51.74 & 32.67 & 8.07 \\

        \midrule

        Ours & GT
        & \textbf{10.34} & 13.48 & \textbf{57.53} & \textbf{70.00} & 5.19
        & 6.48 & \textbf{9.26} & \textbf{62.99} & \textbf{13.66} & 3.89 \\

        & Retrieved
        & 11.10 & \textbf{12.89} & 51.74 & 75.18 & 5.53
        & 6.82 & 11.31 & 59.13 & 15.31 & 2.57 \\

        & Generated
        & 10.62 & 17.32 & 49.19 & 71.89 & 4.53
        & 6.63 & 16.31 & 53.13 & 21.33 & 3.57 \\

        \bottomrule
    \end{tabular*}

\end{table}

\begin{figure}[!t]
    \centering
    \includegraphics[width=\textwidth]{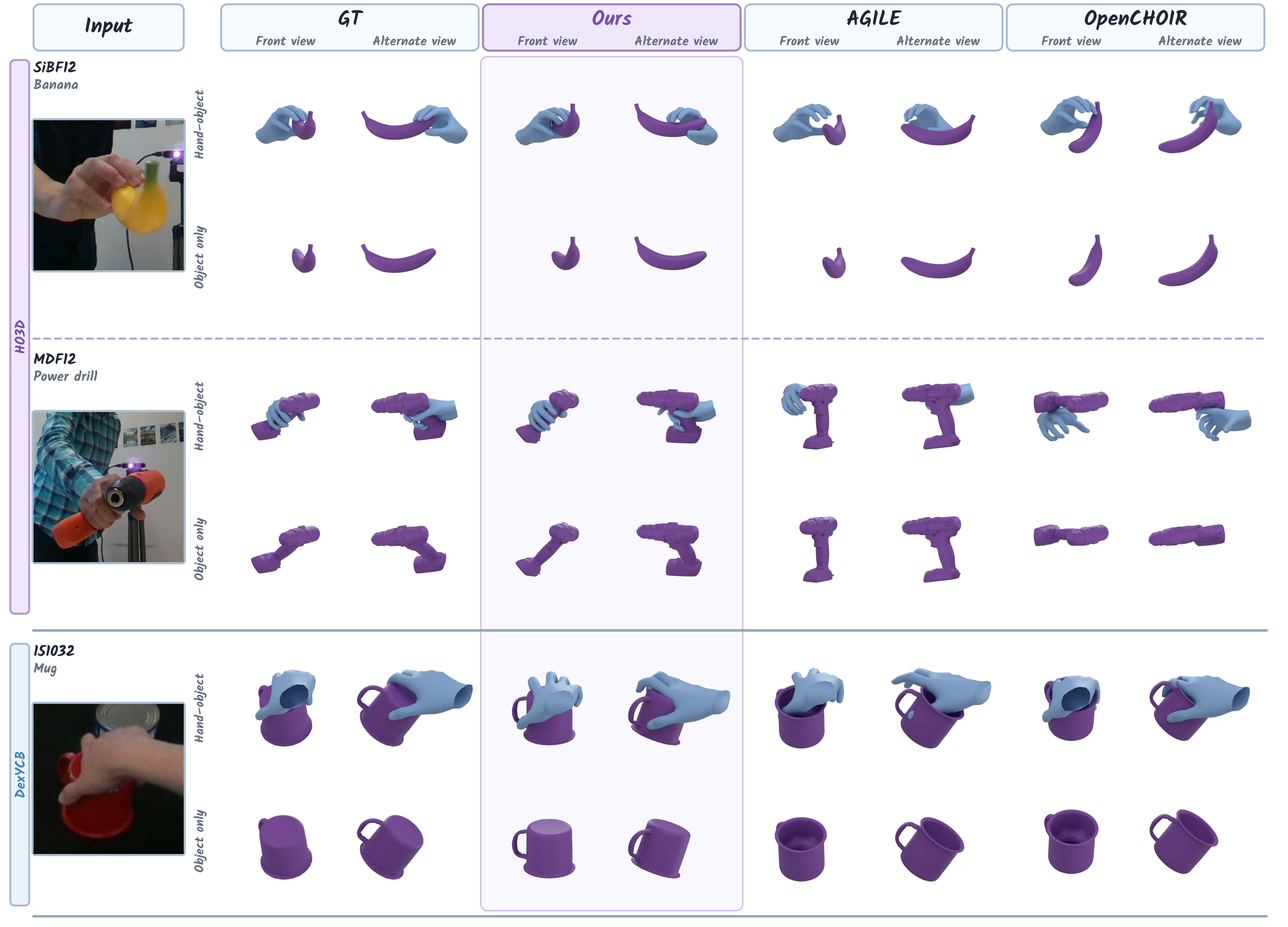}
    \caption{Qualitative comparison. Columns: RGB input, GT, Ours (HOI-GPT), AGILE, and OpenCHOIR. Each case includes hand--object and object-only renderings from two viewpoints, showing object pose and interaction configuration.}
    \label{fig:qualitative}
\end{figure}

\subsection{Comparisons}
\label{sec:comparisons}

\noindent\textbf{Quantitative Evaluation.}
Table~\ref{tab:comparison} compares HOI-GPT with OpenCHOIR and AGILE under GT geometry. HOI-GPT achieves the best hand--object alignment and contact consistency, obtaining the lowest $\mathrm{CD}_h$ and highest TC-F1 on both datasets. Specifically, TC-F1 reaches 57.53\% on DexYCB and 62.99\% on HO3D-v3, exceeding AGILE by 10.21 and 9.62 percentage points, respectively. HOI-GPT also achieves lower ADD-S than both baselines on HO3D-v3 (13.66\,mm), demonstrating improved object pose estimation. On DexYCB, it reduces MPJPE from OpenCHOIR's 13.02\,mm to 10.34\,mm. These results highlight the benefits of explicitly correcting object pose, hand articulation, and contact associations for interaction reconstruction.

\noindent\textbf{Qualitative Comparisons.}
Figure~\ref{fig:qualitative} presents qualitative comparisons on Banana, Power Drill, and Mug cases. Compared with the baselines, HOI-GPT produces more consistent hand--object configurations, particularly in object alignment, hand articulation, and relative placement. These examples complement the quantitative results by illustrating the quality of reconstructed interactions.

\subsection{Challenging Interactions}
\label{sec:challenging_interactions}

Figure~\ref{fig:challenging_interactions} presents in-the-wild examples that evaluate HOI-GPT beyond the benchmark comparisons, focusing on recovery from erroneous initialization and dynamic interaction reconstruction.

\noindent\textbf{Recovery from Erroneous Initialization.}
Figures~\ref{fig:challenging_interactions}(a) and (b) demonstrate the ability of HOI-GPT to correct inaccurate hand and object pose hypotheses. Through contact reasoning and targeted finger editing, the agent resolves unreliable proximity-based contact associations and incorrect finger configurations. It also corrects the erroneous scissors orientation initialized by FoundationPose through comparison between RGB evidence and rendered geometry, without changing the object proxy.

\noindent\textbf{Dynamic Reconstruction.}
Figures~\ref{fig:challenging_interactions}(c) and (d) illustrate reconstruction under evolving contact patterns and rapid object motion. During pen spinning, HOI-GPT updates contact associations to follow frequent transfers between fingers. During scissors rotation, it maintains persistent index-finger engagement while adapting to changing local contact regions. Together, these examples demonstrate the ability to handle both changing contact relationships and rapid manipulation dynamics.

\subsection{Robustness to Proxy Geometry}
\label{sec:proxy_robustness}

We evaluate HOI-GPT with retrieved and generated category-level proxies to assess its robustness to imperfect object geometry. With Retrieved proxies, MPJPE remains close to the GT-geometry results, increasing by only 0.76\,mm on DexYCB and 0.34\,mm on HO3D-v3, while TC-F1 reaches 51.74\% and 59.13\%, respectively. With Generated proxies, HOI-GPT achieves MPJPE of 10.62 and 6.63\,mm, and TC-F1 of 49.19\% and 53.13\% on DexYCB and HO3D-v3, respectively.

\begin{samepage}
These results demonstrate that HOI-GPT maintains effective hand--object reconstruction across different proxy sources.
\par
\end{samepage}

\begin{figure}[!t]
\centering
\includegraphics[width=\linewidth]{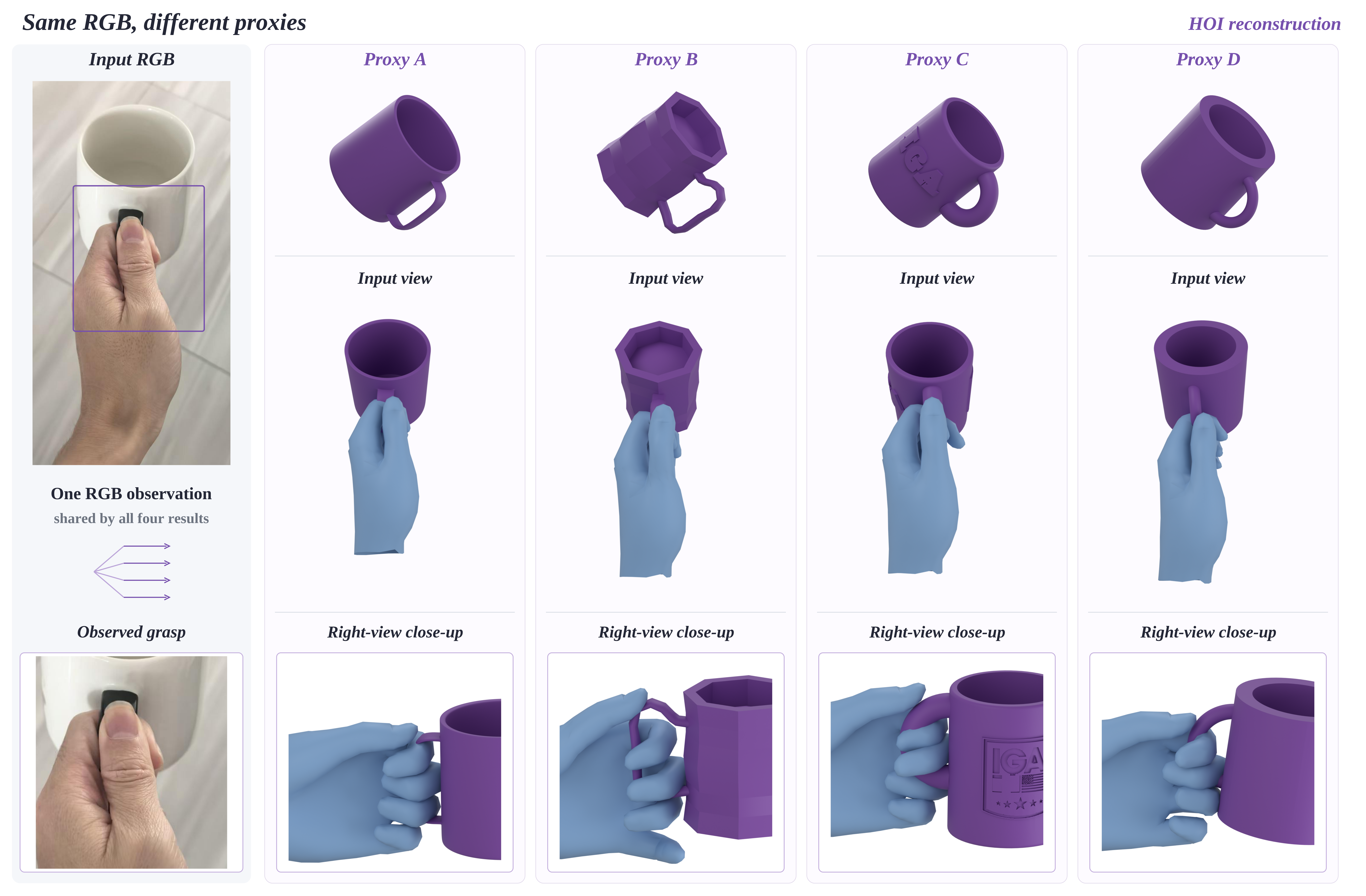}
\caption{Same mug observation with four fixed proxies (A--D). Left: RGB input and grasp close-up. Each independent initialization yields an input-view reconstruction and side-view close-up; proxy geometry stays fixed during pose and hand refinement.}
\label{fig:proxy_robustness}
\end{figure}

Figure~\ref{fig:proxy_robustness} further illustrates interaction adaptation using four independently initialized, fixed mug proxies. Despite differences in proxy geometry, HOI-GPT refines object pose, contact, and hand configuration while keeping the proxy geometry unchanged.

\subsection{Ablation Studies}
\label{sec:ablation}

We conduct two groups of ablations on DexYCB using GT object meshes to investigate the contributions of agentic planning, execution feedback, and individual geometric and temporal components.

\noindent\textbf{Agent and Feedback Ablation.}
\par\nopagebreak[4]
As shown in Table~\ref{tab:agent_ablation}, all configurations share the same initialization, geometric optimization tools, and evaluation protocol, differing only in their control strategies. Agentic planning increases TC-F1 from 38.72\% to 50.26\%, while execution feedback further improves it to 57.53\% and reduces $\mathrm{CD}_h$ from 18.74 to 13.48~cm$^2$. These results demonstrate the complementary benefits of adaptive operation selection and feedback-guided revision.
\par

\noindent\textbf{Component-wise Ablation.}

Table~\ref{tab:ablation} evaluates the contribution of each component by removing it independently. Removing object pose refinement increases $\mathrm{CD}_h$ from 13.48 to 38.42~cm$^2$ and reduces TC-F1 from 57.53\% to 47.06\%, highlighting its importance for hand--object alignment. Replacing contact reasoning with nearest-neighbor correspondences causes the largest degradation in contact consistency, reducing TC-F1 to 20.78\% and increasing PR to 11.41\%, demonstrating the importance of explicit contact reasoning beyond geometric proximity.

The remaining ablations reveal complementary contributions from hand and temporal refinement. Removing finger editing reduces TC-F1 to 52.31\%, despite slightly improving PR, indicating that global pose accuracy and penetration alone do not fully capture local interaction quality. Removing hand correction propagation increases MPJPE to 11.67\,mm and reduces TC-F1 to 53.17\%. Removing phase-adaptive propagation further reduces TC-F1 to 54.40\% and increases ADD-S to 79.12\,mm. These results support the complementary roles of local hand correction and phase-adaptive temporal propagation in maintaining consistent interaction reconstruction.

\begin{table}[tp]
    \centering
    \footnotesize
    \setlength{\tabcolsep}{3.5pt}
    \begin{tabular*}{\columnwidth}{@{\extracolsep{\fill}}cc*{5}{c}@{}}
        \toprule
        Agent & Feedback
        & MPJPE $\downarrow$
        & $\mathrm{CD}_h \downarrow$
        & TC-F1 $\uparrow$
        & ADD-S $\downarrow$
        & PR $\downarrow$ \\
        & & (mm) & (cm$^2$) & (\%) & (mm) & (\%) \\
        \midrule
        $\times$ & $\times$
        & 11.96 & 27.85 & 38.72 & 116.31 & 8.62 \\

        $\checkmark$ & $\times$
        & 11.08 & 18.74 & 50.26 & 88.40 & 6.38 \\

        $\checkmark$ & $\checkmark$
        & \textbf{10.34} & \textbf{13.48} & \textbf{57.53}
        & \textbf{70.00} & \textbf{5.19} \\
        \bottomrule
    \end{tabular*}
    \caption{
        Ablation of agentic planning and execution feedback on
DexYCB with GT object meshes. Agent enables MLLM-based planning,
while Feedback enables iterative verification and revision using
execution outcomes. Rows correspond to the static pipeline,
agent without feedback, and full HOI-GPT. Lower is better except
for TC-F1.
    }
    \label{tab:agent_ablation}
\end{table}

\begin{table}[tp]
    \centering
    \footnotesize
    \setlength{\tabcolsep}{3pt}
    \begin{tabular*}{\linewidth}{@{\extracolsep{\fill}}lccccc@{}}
        \toprule
        Configuration
        & MPJPE $\downarrow$
        & $\mathrm{CD}_h \downarrow$
        & TC-F1 $\uparrow$
        & ADD-S $\downarrow$
        & PR $\downarrow$ \\
        & (mm) & (cm$^2$) & (\%) & (mm) & (\%) \\
        \midrule
        w/o Obj. Pose- Ref.
        & 11.82 & 38.42 & 47.06 & 129.54 & 6.89 \\
        w/o Contact Reasoning
        & 11.34 & 29.08 & 20.78 & 80.25 & 11.41 \\
        w/o Finger Editing
        & 10.52 & 13.77 & 52.31 & 74.13 & \textbf{4.33} \\
        w/o Hand Corr. Prop.
        & 11.67 & 16.44 & 53.17 & 81.86 & 5.61 \\
        w/o Phase-Adaptive Prop.
        & 10.34 & \textbf{12.54} & 54.40 & 79.12 & 5.93 \\
        \midrule
        \textbf{Full HOI-GPT}
        & \textbf{10.34} & 13.48 & \textbf{57.53}
        & \textbf{70.00} & 5.19 \\
        \bottomrule
    \end{tabular*}
    \caption{
        Component-wise ablation on DexYCB using GT object meshes.
        Each row removes one component from the full HOI-GPT configuration.
        Obj.: object; Ref.: refinement; Corr.: correction; Prop.: propagation.
        In the w/o Contact Reasoning variant, agent-selected contact
        associations are replaced with nearest-neighbor correspondences.
        Lower is better for all metrics except TC-F1.
    }
    \label{tab:ablation}
\end{table}

\FloatBarrier

\section{Conclusion}
\label{sec:conclusion}

In this work, we present HOI-GPT, an agentic framework for reconstructing
4D hand-object interactions from monocular videos.
Unlike existing approaches that heavily rely on accurate object
geometry and initialization-sensitive optimization, our method
leverages explicit geometric reasoning and editing to recover
plausible interactions using approximate proxy meshes.
By decomposing videos into stable grasp and transition intervals,
we establish reliable interaction anchors through agent-guided
pose refinement and contact reasoning, followed by
interaction-aware temporal propagation.
Our experiments on HO3D-v3, DexYCB, and in-the-wild videos
demonstrate the effectiveness of our approach in recovering
coherent hand-object interactions across diverse objects and
challenging manipulation scenarios.

{\small
\bibliographystyle{plainnat}
\bibliography{main}

@article{romero2017mano,
  author = {Javier Romero and Dimitrios Tzionas and Michael J. Black},
  title = {{Embodied Hands: Modeling and Capturing Hands and Bodies Together}},
  journal = {ACM Transactions on Graphics},
  volume = {36},
  number = {6},
  pages = {245:1--245:17},
  year = {2017},
  url = {https://mano.is.tue.mpg.de/}
}

@inproceedings{pavlakos2024hamer,
  author = {Pavlakos, Georgios and Shan, Dandan and Radosavovic, Ilija and Kanazawa, Angjoo and Fouhey, David and Malik, Jitendra},
  title = {{Reconstructing Hands in 3D with Transformers}},
  booktitle = {Proc. IEEE/CVF CVPR},
  pages = {9826--9836},
  year = {2024},
  url = {https://openaccess.thecvf.com/content/CVPR2024/html/Pavlakos_Reconstructing_Hands_in_3D_with_Transformers_CVPR_2024_paper.html}
}

@inproceedings{potamias2025wilor,
  author = {Potamias, Rolandos Alexandros and Zhang, Jinglei and Deng, Jiankang and Zafeiriou, Stefanos},
  title = {{WiLoR: End-to-end 3D Hand Localization and Reconstruction in-the-wild}},
  booktitle = {Proc. IEEE/CVF CVPR},
  pages = {12242--12254},
  year = {2025},
  url = {https://openaccess.thecvf.com/content/CVPR2025/html/Potamias_WiLoR_End-to-end_3D_Hand_Localization_and_Reconstruction_in-the-wild_CVPR_2025_paper.html}
}

@inproceedings{zhang2025hawor,
  author = {Zhang, Jinglei and Deng, Jiankang and Ma, Chao and Potamias, Rolandos Alexandros},
  title = {{HaWoR: World-Space Hand Motion Reconstruction from Egocentric Videos}},
  booktitle = {Proc. IEEE/CVF CVPR},
  pages = {1805--1815},
  year = {2025},
  url = {https://openaccess.thecvf.com/content/CVPR2025/html/Zhang_HaWoR_World-Space_Hand_Motion_Reconstruction_from_Egocentric_Videos_CVPR_2025_paper.html}
}

@inproceedings{mildenhall2020nerf,
  author = {Ben Mildenhall and Pratul P. Srinivasan and Matthew Tancik and Jonathan T. Barron and Ravi Ramamoorthi and Ren Ng},
  title = {{{NeRF}: Representing Scenes as Neural Radiance Fields for View Synthesis}},
  booktitle = {Proc. ECCV},
  pages = {405--421},
  year = {2020},
  doi = {10.1007/978-3-030-58452-8_24},
  url = {https://www.matthewtancik.com/nerf}
}

@article{kerbl2023gaussians,
  author = {Bernhard Kerbl and Georgios Kopanas and Thomas Leimk{\"u}hler and George Drettakis},
  title = {{{3D} Gaussian Splatting for Real-Time Radiance Field Rendering}},
  journal = {ACM Transactions on Graphics},
  volume = {42},
  number = {4},
  pages = {1--14},
  year = {2023},
  doi = {10.1145/3592433},
  url = {https://repo-sam.inria.fr/fungraph/3d-gaussian-splatting/}
}

@inproceedings{xiang2025trellis,
  author = {Xiang, Jianfeng and Lv, Zelong and Xu, Sicheng and Deng, Yu and Wang, Ruicheng and Zhang, Bowen and Chen, Dong and Tong, Xin and Yang, Jiaolong},
  title = {{Structured 3D Latents for Scalable and Versatile 3D Generation}},
  booktitle = {Proc. IEEE/CVF CVPR},
  pages = {21469--21480},
  year = {2025},
  url = {https://openaccess.thecvf.com/content/CVPR2025/html/Xiang_Structured_3D_Latents_for_Scalable_and_Versatile_3D_Generation_CVPR_2025_paper.html}
}

@misc{hunyuan2025hunyuan3d,
  author = {Zibo Zhao and Zeqiang Lai and Qingxiang Lin and Yunfei Zhao and Haolin Liu and Shuhui Yang and Yifei Feng and Mingxin Yang and Sheng Zhang and Xianghui Yang and others},
  title = {{{Hunyuan3D} 2.0: Scaling Diffusion Models for High Resolution Textured {3D} Assets Generation}},
  year = {2025},
  note = {arXiv preprint arXiv:2501.12202},
  url = {https://arxiv.org/abs/2501.12202}
}

@inproceedings{shi2026agile,
  author = {Jin-Chuan Shi and Binhong Ye and Tao Liu and Junzhe He and Yangjinhui Xu and Xiaoyang Liu and Zeju Li and Hao Chen and Chunhua Shen},
  title = {{{AGILE}: Hand-object Interaction Reconstruction from Video via Agentic Generation}},
  booktitle = {ACM SIGGRAPH 2026 Conference Papers},
  year = {2026},
  url = {https://arxiv.org/abs/2602.04672}
}

@inproceedings{fan2024hold,
  author = {Fan, Zicong and Parelli, Maria and Kadoglou, Maria Eleni and Chen, Xu and Kocabas, Muhammed and Black, Michael J. and Hilliges, Otmar},
  title = {{HOLD: Category-agnostic 3D Reconstruction of Interacting Hands and Objects from Video}},
  booktitle = {Proc. IEEE/CVF CVPR},
  pages = {494--504},
  year = {2024},
  url = {https://openaccess.thecvf.com/content/CVPR2024/html/Fan_HOLD_Category-agnostic_3D_Reconstruction_of_Interacting_Hands_and_Objects_from_CVPR_2024_paper.html}
}

@inproceedings{on2025bigs,
  author = {On, Jeongwan and Gwak, Kyeonghwan and Kang, Gunyoung and Cha, Junuk and Hwang, Soohyun and Hwang, Hyein and Baek, Seungryul},
  title = {{BIGS: Bimanual Category-agnostic Interaction Reconstruction from Monocular Videos via 3D Gaussian Splatting}},
  booktitle = {Proc. IEEE/CVF CVPR},
  pages = {17437--17447},
  year = {2025},
  url = {https://openaccess.thecvf.com/content/CVPR2025/html/On_BIGS_Bimanual_Category-agnostic_Interaction_Reconstruction_from_Monocular_Videos_via_3D_CVPR_2025_paper.html}
}

@inproceedings{wang2025magichoi,
  author = {Wang, Shibo and He, Haonan and Parelli, Maria and Gebhardt, Christoph and Fan, Zicong and Song, Jie},
  title = {{MagicHOI: Leveraging 3D Priors for Accurate Hand-object Reconstruction from Short Monocular Video Clips}},
  booktitle = {Proc. IEEE/CVF ICCV},
  pages = {5957--5968},
  year = {2025},
  url = {https://openaccess.thecvf.com/content/ICCV2025/html/Wang_MagicHOI_Leveraging_3D_Priors_for_Accurate_Hand-object_Reconstruction_from_Short_ICCV_2025_paper.html}
}

@inproceedings{zhu2026rohit,
  author = {Zhu, Zhifan and Bansal, Siddhant and Tripathi, Shashank and Damen, Dima},
  title = {{Reconstructing Objects along Hand Interaction Timelines in Egocentric Video}},
  booktitle = {Proc. IEEE/CVF CVPR Workshops},
  pages = {3955--3965},
  year = {2026},
  url = {https://openaccess.thecvf.com/content/CVPR2026W/SenseOfSpace/html/Zhu_Reconstructing_Objects_along_Hand_Interaction_Timelines_in_Egocentric_Video_CVPRW_2026_paper.html}
}

@article{xu2026openchoir,
  author = {Hao Xu and Yilin Liu and Yinqiao Wang and Chi-Wing Fu and Niloy J. Mitra},
  title = {{{Open-CHOIR}: Open-world Contact-aware {4D} Hand-Object Interaction Reconstruction}},
  journal = {ACM Transactions on Graphics},
  volume = {45},
  number = {6},
  year = {2026},
  url = {https://arxiv.org/abs/2605.20992}
}

@inproceedings{wang2026arthoi,
  author = {Wang, Zikai and Zhang, Zhilu and Wang, Yiqing and Li, Hui and Zuo, Wangmeng},
  title = {{ArtHOI: Taming Foundation Models for Monocular 4D Reconstruction of Hand-Articulated-Object Interactions}},
  booktitle = {Proc. IEEE/CVF CVPR},
  pages = {15998--16009},
  year = {2026},
  url = {https://openaccess.thecvf.com/content/CVPR2026/html/Wang_ArtHOI_Taming_Foundation_Models_for_Monocular_4D_Reconstruction_of_Hand-Articulated-Object_CVPR_2026_paper.html}
}

@inproceedings{wang2025moge,
  author = {Wang, Ruicheng and Xu, Sicheng and Dai, Cassie and Xiang, Jianfeng and Deng, Yu and Tong, Xin and Yang, Jiaolong},
  title = {{MoGe: Unlocking Accurate Monocular Geometry Estimation for Open-Domain Images with Optimal Training Supervision}},
  booktitle = {Proc. IEEE/CVF CVPR},
  pages = {5261--5271},
  year = {2025},
  url = {https://openaccess.thecvf.com/content/CVPR2025/html/Wang_MoGe_Unlocking_Accurate_Monocular_Geometry_Estimation_for_Open-Domain_Images_with_CVPR_2025_paper.html}
}

@inproceedings{wen2024foundationpose,
  author = {Wen, Bowen and Yang, Wei and Kautz, Jan and Birchfield, Stan},
  title = {{FoundationPose: Unified 6D Pose Estimation and Tracking of Novel Objects}},
  booktitle = {Proc. IEEE/CVF CVPR},
  pages = {17868--17879},
  year = {2024},
  url = {https://openaccess.thecvf.com/content/CVPR2024/html/Wen_FoundationPose_Unified_6D_Pose_Estimation_and_Tracking_of_Novel_Objects_CVPR_2024_paper.html}
}

@inproceedings{hampali2020honnotate,
  author = {Hampali, Shreyas and Rad, Mahdi and Oberweger, Markus and Lepetit, Vincent},
  title = {{HOnnotate: A Method for 3D Annotation of Hand and Object Poses}},
  booktitle = {Proc. IEEE/CVF CVPR},
  pages = {3196--3206},
  year = {2020},
  url = {https://openaccess.thecvf.com/content_CVPR_2020/html/Hampali_HOnnotate_A_Method_for_3D_Annotation_of_Hand_and_Object_CVPR_2020_paper.html}
}

@misc{hampali2021ho3dv3,
  author = {Shreyas Hampali and Sayan Deb Sarkar and Vincent Lepetit},
  title = {{{HO-3D\_v3}: Improving the Accuracy of Hand-Object Annotations of the {HO-3D} Dataset}},
  year = {2021},
  note = {arXiv preprint arXiv:2107.00887},
  url = {https://arxiv.org/abs/2107.00887}
}

@inproceedings{chao2021dexycb,
  author = {Chao, Yu-Wei and Yang, Wei and Xiang, Yu and Molchanov, Pavlo and Handa, Ankur and Tremblay, Jonathan and Narang, Yashraj S. and Van Wyk, Karl and Iqbal, Umar and Birchfield, Stan and Kautz, Jan and Fox, Dieter},
  title = {{DexYCB: A Benchmark for Capturing Hand Grasping of Objects}},
  booktitle = {Proc. IEEE/CVF CVPR},
  pages = {9044--9053},
  year = {2021},
  url = {https://openaccess.thecvf.com/content/CVPR2021/html/Chao_DexYCB_A_Benchmark_for_Capturing_Hand_Grasping_of_Objects_CVPR_2021_paper.html}
}

@inproceedings{Jiang_2025_CVPR,
  author = {Jiang, Shijian and Ye, Qi and Xie, Rengan and Huo, Yuchi and Chen, Jiming},
  title = {{Hand-held Object Reconstruction from RGB Video with Dynamic Interaction}},
  booktitle = {Proc. IEEE/CVF CVPR},
  pages = {12220--12230},
  year = {2025},
  url = {https://openaccess.thecvf.com/content/CVPR2025/html/Jiang_Hand-held_Object_Reconstruction_from_RGB_Video_with_Dynamic_Interaction_CVPR_2025_paper.html}
}

@inproceedings{boukhayma2019hand,
  author = {Boukhayma, Adnane and Bem, Rodrigo de and Torr, Philip H.S.},
  title = {{3D Hand Shape and Pose From Images in the Wild}},
  booktitle = {Proc. IEEE/CVF CVPR},
  pages = {10843--10852},
  year = {2019},
  url = {https://openaccess.thecvf.com/content_CVPR_2019/html/Boukhayma_3D_Hand_Shape_and_Pose_From_Images_in_the_Wild_CVPR_2019_paper.html}
}

@inproceedings{zhang2019handmesh,
  author = {Zhang, Xiong and Li, Qiang and Mo, Hong and Zhang, Wenbo and Zheng, Wen},
  title = {{End-to-End Hand Mesh Recovery From a Monocular RGB Image}},
  booktitle = {Proc. IEEE/CVF ICCV},
  pages = {2354--2364},
  year = {2019},
  url = {https://openaccess.thecvf.com/content_ICCV_2019/html/Zhang_End-to-End_Hand_Mesh_Recovery_From_a_Monocular_RGB_Image_ICCV_2019_paper.html}
}

@inproceedings{zhou2020handcapture,
  author = {Zhou, Yuxiao and Habermann, Marc and Xu, Weipeng and Habibie, Ikhsanul and Theobalt, Christian and Xu, Feng},
  title = {{Monocular Real-Time Hand Shape and Motion Capture Using Multi-Modal Data}},
  booktitle = {Proc. IEEE/CVF CVPR},
  pages = {5346--5355},
  year = {2020},
  url = {https://openaccess.thecvf.com/content_CVPR_2020/html/Zhou_Monocular_Real-Time_Hand_Shape_and_Motion_Capture_Using_Multi-Modal_Data_CVPR_2020_paper.html}
}

@inproceedings{yang2020seqhand,
  author = {Yang, John and Chang, Hyung Jin and Lee, Seungeui and Kwak, Nojun},
  title = {{SeqHAND: RGB-Sequence-Based 3D Hand Pose and Shape Estimation}},
  booktitle = {Proc. ECCV},
  pages = {122--139},
  year = {2020},
  doi = {10.1007/978-3-030-58610-2_8},
  url = {https://www.ecva.net/papers/eccv_2020/papers_ECCV/html/1491_ECCV_2020_paper.php}
}

@inproceedings{fu2023deformer,
  author = {Fu, Qichen and Liu, Xingyu and Xu, Ran and Niebles, Juan Carlos and Kitani, Kris M.},
  title = {{Deformer: Dynamic Fusion Transformer for Robust Hand Pose Estimation}},
  booktitle = {Proc. IEEE/CVF ICCV},
  pages = {23600--23611},
  year = {2023},
  url = {https://openaccess.thecvf.com/content/ICCV2023/html/Fu_Deformer_Dynamic_Fusion_Transformer_for_Robust_Hand_Pose_Estimation_ICCV_2023_paper.html}
}

@inproceedings{yu2025dynhamr,
  author = {Yu, Zhengdi and Zafeiriou, Stefanos and Birdal, Tolga},
  title = {{Dyn-HaMR: Recovering 4D Interacting Hand Motion from a Dynamic Camera}},
  booktitle = {Proc. IEEE/CVF CVPR},
  pages = {27716--27726},
  year = {2025},
  url = {https://openaccess.thecvf.com/content/CVPR2025/html/Yu_Dyn-HaMR_Recovering_4D_Interacting_Hand_Motion_from_a_Dynamic_Camera_CVPR_2025_paper.html}
}

@inproceedings{hasson2019obman,
  author = {Hasson, Yana and Varol, Gul and Tzionas, Dimitrios and Kalevatykh, Igor and Black, Michael J. and Laptev, Ivan and Schmid, Cordelia},
  title = {{Learning Joint Reconstruction of Hands and Manipulated Objects}},
  booktitle = {Proc. IEEE/CVF CVPR},
  pages = {11807--11816},
  year = {2019},
  url = {https://openaccess.thecvf.com/content_CVPR_2019/html/Hasson_Learning_Joint_Reconstruction_of_Hands_and_Manipulated_Objects_CVPR_2019_paper.html}
}

@inproceedings{yang2021cpf,
  author = {Yang, Lixin and Zhan, Xinyu and Li, Kailin and Xu, Wenqiang and Li, Jiefeng and Lu, Cewu},
  title = {{CPF: Learning a Contact Potential Field To Model the Hand-Object Interaction}},
  booktitle = {Proc. IEEE/CVF ICCV},
  pages = {11097--11106},
  year = {2021},
  url = {https://openaccess.thecvf.com/content/ICCV2021/html/Yang_CPF_Learning_a_Contact_Potential_Field_To_Model_the_Hand-Object_ICCV_2021_paper.html}
}

@inproceedings{grady2021contactopt,
  author = {Grady, Patrick and Tang, Chengcheng and Twigg, Christopher D. and Vo, Minh and Brahmbhatt, Samarth and Kemp, Charles C.},
  title = {{ContactOpt: Optimizing Contact To Improve Grasps}},
  booktitle = {Proc. IEEE/CVF CVPR},
  pages = {1471--1481},
  year = {2021},
  url = {https://openaccess.thecvf.com/content/CVPR2021/html/Grady_ContactOpt_Optimizing_Contact_To_Improve_Grasps_CVPR_2021_paper.html}
}

@inproceedings{chen2022alignsdf,
  author = {Chen, Zerui and Hasson, Yana and Schmid, Cordelia and Laptev, Ivan},
  title = {{AlignSDF: Pose-Aligned Signed Distance Fields for Hand-Object Reconstruction}},
  booktitle = {Proc. ECCV},
  pages = {231--248},
  year = {2022},
  doi = {10.1007/978-3-031-19769-7_14},
  url = {https://www.ecva.net/papers/eccv_2022/papers_ECCV/html/1549_ECCV_2022_paper.php}
}

@inproceedings{liu2021hoi,
  author = {Liu, Shaowei and Jiang, Hanwen and Xu, Jiarui and Liu, Sifei and Wang, Xiaolong},
  title = {{Semi-Supervised 3D Hand-Object Poses Estimation With Interactions in Time}},
  booktitle = {Proc. IEEE/CVF CVPR},
  pages = {14687--14697},
  year = {2021},
  url = {https://openaccess.thecvf.com/content/CVPR2021/html/Liu_Semi-Supervised_3D_Hand-Object_Poses_Estimation_With_Interactions_in_Time_CVPR_2021_paper.html}
}

@inproceedings{ye2022whats,
  author = {Ye, Yufei and Gupta, Abhinav and Tulsiani, Shubham},
  title = {{What's in Your Hands? 3D Reconstruction of Generic Objects in Hands}},
  booktitle = {Proc. IEEE/CVF CVPR},
  pages = {3895--3905},
  year = {2022},
  url = {https://openaccess.thecvf.com/content/CVPR2022/html/Ye_Whats_in_Your_Hands_3D_Reconstruction_of_Generic_Objects_in_CVPR_2022_paper.html}
}

@inproceedings{ye2023diffhoi,
  author = {Ye, Yufei and Hebbar, Poorvi and Gupta, Abhinav and Tulsiani, Shubham},
  title = {{Diffusion-Guided Reconstruction of Everyday Hand-Object Interaction Clips}},
  booktitle = {Proc. IEEE/CVF ICCV},
  pages = {19717--19728},
  year = {2023},
  url = {https://openaccess.thecvf.com/content/ICCV2023/html/Ye_Diffusion-Guided_Reconstruction_of_Everyday_Hand-Object_Interaction_Clips_ICCV_2023_paper.html}
}

@inproceedings{ye2024ghop,
  author = {Ye, Yufei and Gupta, Abhinav and Kitani, Kris and Tulsiani, Shubham},
  title = {{G-HOP: Generative Hand-Object Prior for Interaction Reconstruction and Grasp Synthesis}},
  booktitle = {Proc. IEEE/CVF CVPR},
  pages = {1911--1920},
  year = {2024},
  url = {https://openaccess.thecvf.com/content/CVPR2024/html/Ye_G-HOP_Generative_Hand-Object_Prior_for_Interaction_Reconstruction_and_Grasp_Synthesis_CVPR_2024_paper.html}
}

@inproceedings{liu2025easyhoi,
  author = {Liu, Yumeng and Long, Xiaoxiao and Yang, Zemin and Liu, Yuan and Habermann, Marc and Theobalt, Christian and Ma, Yuexin and Wang, Wenping},
  title = {{EasyHOI: Unleashing the Power of Large Models for Reconstructing Hand-Object Interactions in the Wild}},
  booktitle = {Proc. IEEE/CVF CVPR},
  pages = {7037--7047},
  year = {2025},
  url = {https://openaccess.thecvf.com/content/CVPR2025/html/Liu_EasyHOI_Unleashing_the_Power_of_Large_Models_for_Reconstructing_Hand-Object_CVPR_2025_paper.html}
}

@article{hong2023lrm,
  author = {Hong, Yicong and Zhang, Kai and Gu, Jiuxiang and Bi, Sai and Zhou, Yang and Liu, Difan and Liu, Feng and Sunkavalli, Kalyan and Bui, Trung and Tan, Hao},
  title = {{LRM: Large Reconstruction Model for Single Image to 3D}},
  journal = {arXiv preprint arXiv:2311.04400},
  year = {2023},
  url = {https://arxiv.org/abs/2311.04400}
}

@inproceedings{liu2023zero123,
  author = {Liu, Ruoshi and Wu, Rundi and Van Hoorick, Basile and Tokmakov, Pavel and Zakharov, Sergey and Vondrick, Carl},
  title = {{Zero-1-to-3: Zero-shot One Image to 3D Object}},
  booktitle = {Proc. IEEE/CVF ICCV},
  pages = {9298--9309},
  year = {2023},
  url = {https://openaccess.thecvf.com/content/ICCV2023/html/Liu_Zero-1-to-3_Zero-shot_One_Image_to_3D_Object_ICCV_2023_paper.html}
}

@inproceedings{long2024wonder3d,
  author = {Long, Xiaoxiao and Guo, Yuan-Chen and Lin, Cheng and Liu, Yuan and Dou, Zhiyang and Liu, Lingjie and Ma, Yuexin and Zhang, Song-Hai and Habermann, Marc and Theobalt, Christian and Wang, Wenping},
  title = {{Wonder3D: Single Image to 3D using Cross-Domain Diffusion}},
  booktitle = {Proc. IEEE/CVF CVPR},
  pages = {9970--9980},
  year = {2024},
  url = {https://openaccess.thecvf.com/content/CVPR2024/html/Long_Wonder3D_Single_Image_to_3D_using_Cross-Domain_Diffusion_CVPR_2024_paper.html}
}

@inproceedings{tang2024lgm,
  author = {Tang, Jiaxiang and Chen, Zhaoxi and Chen, Xiaokang and Wang, Tengfei and Zeng, Gang and Liu, Ziwei},
  title = {{LGM: Large Multi-View Gaussian Model for High-Resolution 3D Content Creation}},
  booktitle = {Proc. ECCV},
  pages = {1--18},
  year = {2024},
  doi = {10.1007/978-3-031-73235-5_1},
  url = {https://www.ecva.net/papers/eccv_2024/papers_ECCV/html/465_ECCV_2024_paper.php}
}

@article{xu2024instantmesh,
  author = {Xu, Jiale and Cheng, Weihao and Gao, Yiming and Wang, Xintao and Gao, Shenghua and Shan, Ying},
  title = {{InstantMesh: Efficient 3D Mesh Generation from a Single Image with Sparse-view Large Reconstruction Models}},
  journal = {arXiv preprint arXiv:2404.07191},
  year = {2024},
  url = {https://arxiv.org/abs/2404.07191}
}

@inproceedings{schoenberger2016sfm,
  author = {Schonberger, Johannes L. and Frahm, Jan-Michael},
  title = {{Structure-From-Motion Revisited}},
  booktitle = {Proc. IEEE CVPR},
  pages = {4104--4113},
  year = {2016},
  url = {https://openaccess.thecvf.com/content_cvpr_2016/html/Schonberger_Structure-From-Motion_Revisited_CVPR_2016_paper.html}
}
}
\end{document}